\documentclass[runningheads]{llncs}
\usepackage[T1]{fontenc}
\usepackage{booktabs}
\usepackage{graphicx}
\usepackage{hyperref}
\usepackage{amsmath}
\usepackage{booktabs}
\usepackage{multirow}
\usepackage{multicol}
\usepackage{color}

\begin{document}
\title{Redefining Emergency Spinal Imaging Pathways: A Feasibility Study using Synthetic MRI from CT in the Diagnosis of Cauda Equina Syndrome}

\titlerunning{Redefining Emergency Spinal Imaging Pathways with AI}
%
%

\author{Paul Banahan \inst{1,2,3,4} \and
        Prateek Mathur \inst{1,2} \and
        Jane Burns \inst{3} \and
        Aonghus Lawlor \inst{1,2} \and
        Peter MacMahon \inst{3}  
} 
\authorrunning{Banahan et al.}
\institute{School of Computer Science, University College Dublin \and
           Rinn Artificial Intelligence: Research \& Innovation in Data Science and AI \and
           Mater Misericordiae University Hospital 
           }

%
\maketitle              
\begin{abstract}
Suspected Cauda Equina Syndrome (CES) is a time-critical emergency in which delayed diagnosis and intervention can result in severe neurological harm. MRI is the reference standard for assessment, but access may be limited by scanner availability, acquisition time, cost, and patient-specific constraints. CT is more widely available in emergency settings, but the soft-tissue information required to support diagnostic and surgical decision-making in suspected CES may not be reliably available from CT alone. This creates an unmet clinical need for approaches that bridge accessible CT imaging and MRI-level anatomical information. We present a pilot feasibility study of synthetic MRI generation from CT using a real-world emergency spine imaging dataset. Our contributions are threefold: first, we evaluate representative off-the-shelf generative paradigms, including paired GAN-based translation, diffusion-based synthesis, unpaired translation, and bridge-diffusion approaches; second, we assess outputs using quantitative metrics spanning pixel fidelity, structural similarity, perceptual similarity, and distributional similarity; and third, we conduct a blinded, randomised comparative reader study evaluating overall quality, anatomical plausibility, pathological clarity, and model preference. Our findings demonstrate the technical feasibility of CT-to-MRI synthesis in this constrained clinical setting, while highlighting discrepancies between quantitative metrics and expert judgement. These results support further investigation of synthetic MRI as a feasible adjunct for addressing the unmet need for MRI-like information in emergency spine imaging pathways.
\end{abstract}
\section{Introduction}

Suspected Cauda Equina Syndrome (CES) represents a time-critical emergency in which delayed diagnosis and intervention can lead to severe and potentially irreversible neurological harm \cite{mcnamee2013imaging}. Magnetic Resonance Imaging is widely regarded as the reference standard for evaluating suspected CES because of its superior soft-tissue contrast and ability to visualise neural compression, disc pathology and canal compromise \cite{mcnamee2013imaging,Dempsey2024}. Yet, access to MRI in emergency settings is not guaranteed and can be constrained by scanner availability, cost, acquisition time, and safety considerations, including patient-specific contraindications such as claustrophobia and non-MR safe implants\cite{esr2024european-8f7}. Computed Tomography (CT), by contrast, is more widely available in emergency departments and can be acquired rapidly \cite{ginde2008availability}. However, the soft-tissue information required to make diagnostic and surgical decisions in suspected CES may not be reliably available in CT only \cite{Dempsey2024}. This creates an unmet clinical need at the interface between the modality that is most accessible and the modality that is most informative.

Cross-modal medical image translation has emerged as a promising application of generative AI in radiology \cite{kazerouni2023diffusion-98e,mcnaughton2023machine-a23}, offering a potential route to address this clinical need by synthesising MRI-like information directly from CT. In suspected CES, CT-to-MRI synthesis could provide a rapid MRI-like representation of soft-tissue anatomy when MRI is delayed, unavailable, or difficult to acquire. Several generative modelling strategies have been proposed for such translation tasks. GAN-based paired translation methods can learn sharp image-to-image mappings from aligned data, but may be sensitive to training instability and limited output diversity, including mode collapse \cite{han2018gan-based-942,saad2024survey-8e0}. Diffusion-based methods provide a more stable generative framework and have shown strong performance in medical image synthesis \cite{dhariwal2021diffusion-d5b}. Yet, their outputs can depend on sampling strategy, noise schedule, and stochasticity, which may affect anatomical consistency and reproducibility \cite{song2020denoising-3c8,zbey2023unsupervised-25c}. In practical clinical datasets, the requirement for well-paired data can also limit the applicability of several state-of-the-art methods, motivating interest in unpaired image-to-image translation approaches \cite{ContourDiffusion}, while bridge-based diffusion formulations have been proposed specifically for modality translation tasks \cite{Li2023}. Despite this promise, synthetic images may appear visually plausible while hallucinating structures, distorting anatomy, or suppressing pathological features, thereby undermining clinical trust \cite{wolterink2021generative-f6b}. Successful CT-to-MRI translation therefore requires not only realistic image generation, but evidence that outputs remain anatomically plausible and clinically interpretable.

Feasibility in medical image synthesis is commonly assessed through image similarity metrics, downstream task performance using synthetic data, and reader-based or Turing-style evaluations that assess whether generated images appear realistic or clinically plausible \cite{mathur2025simulation-8b7,dohmen2024five,seyfarth2025simulation-566}. However, many such evaluations are developed around large public datasets and well-represented imaging tasks. Far fewer studies examine whether these models remain technically feasible in emergency imaging contexts, where datasets are small, pathology is rare, and the clinical question depends on preserving subtle but critical anatomical and pathological features. This leaves an important gap in understanding whether CT-to-MRI synthesis can produce reliable MRI-like representations for suspected CES, rather than simply plausible-looking synthetic images.

In this work, we present a pilot feasibility study of CT-to-MRI synthesis for suspected CES using a real-world, small-scale emergency spine imaging dataset. Our objective is not to introduce a new generative architecture, but to examine whether representative contemporary paired and unpaired generative AI methods are technically feasible under practical clinical data constraints. To this end, we compare off-the-shelf approaches spanning GAN and diffusion based approaches. Our contribution is threefold: first, we assess the feasibility of synthetic MRI generation from CT in an under-represented emergency spine imaging setting; second, we provide a comprehensive quantitative evaluation across pixel fidelity, structural similarity, perceptual similarity, and distributional similarity metrics; and third, we complement these metrics with a blinded, randomised comparative reader study assessing overall quality, anatomical plausibility, pathological clarity, and relative model preference. Through this combined evaluation, we examine whether these established generative approaches can produce reliable MRI-like outputs that are not only quantitatively plausible, but also visually and anatomically credible in a clinically constrained suspected CES pathway.

\section{Methods} \label{sec:Methods}

\subsection{Dataset} \label{sec:Dataset}
\begin{figure}[!b]
    \centering
    \includegraphics[width=0.45\linewidth]{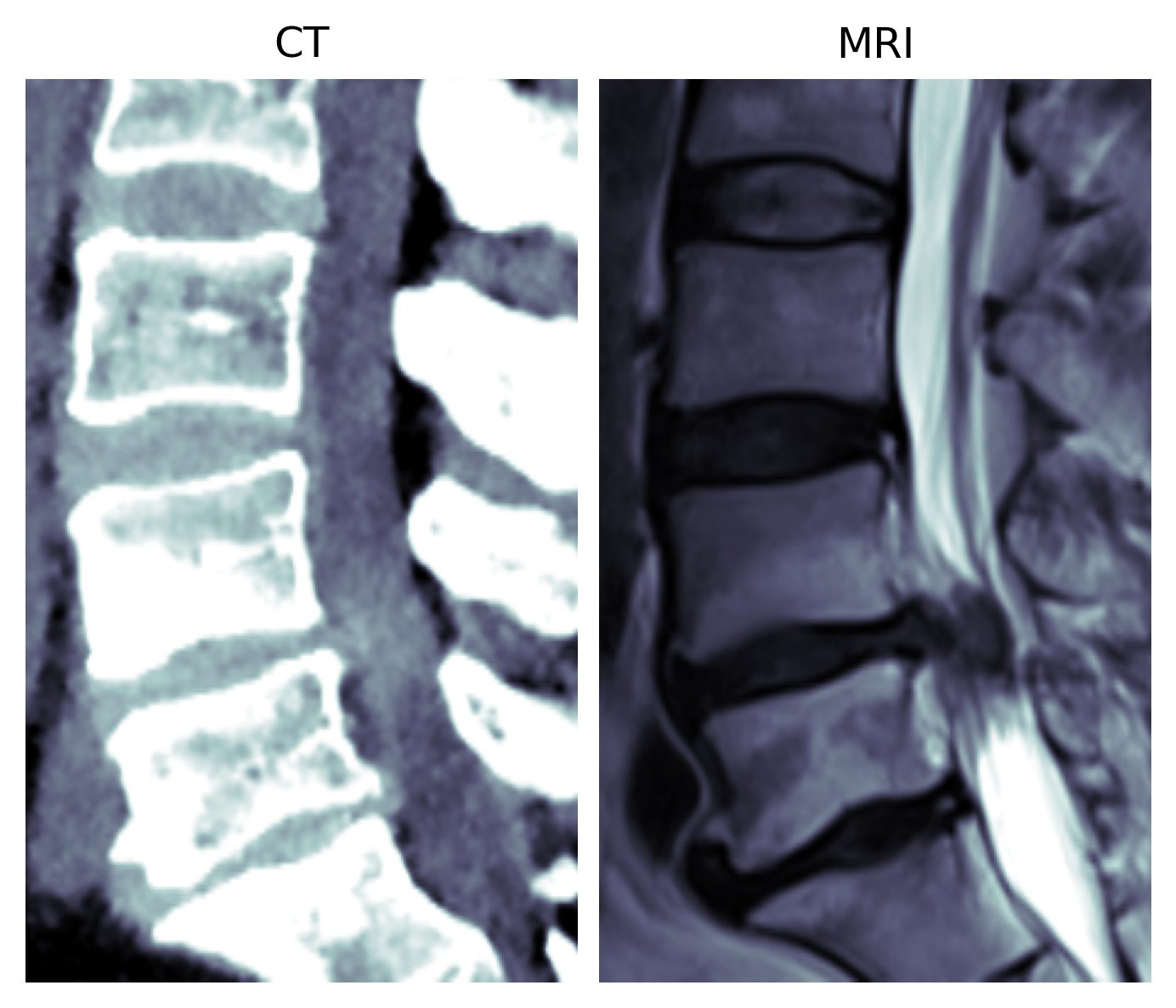}
    \caption{CT and T2-weighted MRI (sagittal plane) from a patient in the Lumbar Spine dataset presenting with Cauda Equina Syndrome at the L4–L5 vertebral level.}
    \label{fig:DatasetExample}
\end{figure}
\autoref{fig:DatasetExample} shows example co-registered CT and T2-weighted MRI pairs in sagittal plane from our dataset. The dataset consists of 66 patients with paired lumbar spine CT and T2-weighted MRI scans acquired within 24 hours of each other for patients presenting to the emergency department with suspected CES~\cite{Dempsey2024}. The CT imaging protocol is optimized for CES detection and soft tissue conspicuity~\cite{Dempsey2024}.  All CT-MRI image pairs have been co-registered by expert radiologists. The dataset was split into 70:20:10 patients for training, validation, and testing. 2D sagittal slices were extracted from the original 3D volumes. The images have non-isotropic resolution, with slice thickness and in-plane pixel spacing varying between patients. To avoid distortion of critical anatomical features and minimise interpolation artefacts, we adopted a 2D slice-by-slice approach, which provides greater robustness to heterogeneous image resolution at the cost of explicitly modelling inter-slice consistency. All images were min--max normalised before being input to the models. Images were cropped between the L1 vertebra and the sacrum using anatomical landmarks, and resized to $256 \times 256$ pixels to ensure uniform input dimensions. 

\begin{figure}
    \centering
    \includegraphics[width=\linewidth]{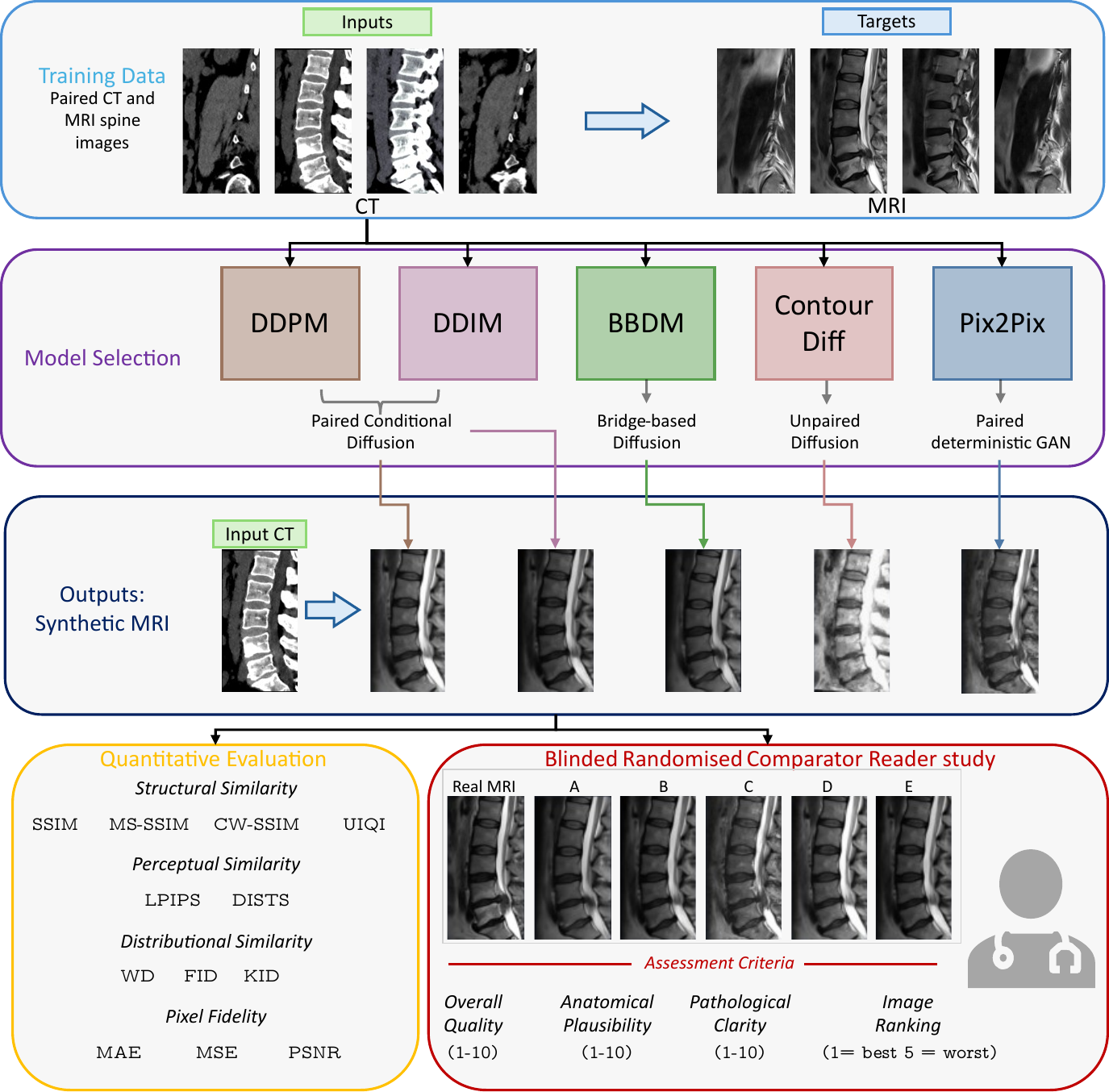}
    \caption{Overview of the CT-to-MRI synthesis and evaluation framework. Paired emergency spine CT and MRI images are used to train five generative models: DDPM, DDIM, BBDM, Contour Diffusion, and Pix2Pix. Each model generates a synthetic MRI output from the same CT input, enabling direct comparison across methods. Outputs are assessed using quantitative metrics and a blinded, randomised comparative reader study. In the reader study, anonymised model outputs are presented to an expert reader, who assesses overall quality, anatomical plausibility, and pathological clarity for each image, and provides a relative ranking of the synthetic outputs. This combined evaluation examines the technical feasibility of synthetic MRI generation for suspected Cauda Equina Syndrome.}
    \label{fig:overview}
\end{figure}


\subsection{Model selection and training}


The design of this study is presented in \autoref{fig:overview}. To study the feasibility of established generative modelling paradigms for CT-to-MRI synthesis we selected representative off-the-shelf methods that span paired and unpaired modality translation methods across GAN and diffusion methods. Pix2Pix \cite{pix2pix2017} was included as a paired conditional GAN baseline because it represents a widely used deterministic image-to-image translation framework for aligned source-target data. Standard Denoising Diffusion Probabilistic models (DDPM) \cite{ho2020denoising-6cc} learn the underlying distribution of data and learn to reverse a gradual noising process to produce high-fidelity image conditioned on the input CT. We also examined the impact of the DDIM sampling strategy \cite{song2020denoising-3c8}, which provides more efficient and potentially more deterministic sample outputs. In addition, we assess the impact of unpaired training regime by adapting the ContourDiff \cite{ContourDiffusion} model. Lastly, we included the Brownian Bridge diffusion model (BBDM) \cite{Li2023} as a domain anchored image-to-image translation method. Including BBDM allowed us to assess whether a diffusion bridge formulation provides advantages for CT-to-MRI synthesis under limited-data clinical conditions.

All models were trained under identical data splits as the 2D sagittal CT as the input and the MRI as the target image on a single NVIDIA 4090 GPU, for 500 epochs and a batch size of 4 and an MS-SSIM loss objective. Implementation for the models were taken from the official codebases for Pix2Pix, BBDM and ContourDiff \cite{pix2pix2017,Li2023,ContourDiffusion}, adapted from the HuggingFace diffusers library \cite{von-platen-etal-2022-diffusers} for DDPM and DDIM.

\subsection{Quantitative Evaluation Methods}
Quantitative evaluation was performed using a complementary set of image quality metrics, grouped into four families. Pixel-fidelity metrics included Mean Squared Error (MSE), Mean Absolute Error (MAE), and Peak Signal-to-Noise Ratio (PSNR), which measure direct intensity-level agreement between generated and reference MRI. Structural similarity metrics included Structural Similarity Index Measure (SSIM), Multi-Scale SSIM (MS-SSIM), Complex Wavelet SSIM (CW-SSIM), and the Universal Image Quality Index (UIQI), which assess preservation of local image structure, contrast, and structural correspondence. Perceptual similarity was assessed using Learned Perceptual Image Patch Similarity (LPIPS) and Deep Image Structure and Texture Similarity (DISTS), which compare images using feature-based representations intended to better reflect perceptual image differences \cite{dohmen2024similarity-f53}. Distributional similarity was assessed using Wasserstein Distance (WD), Fréchet Inception Distance (FID), and Kernel Inception Distance (KID), which compare the overall distribution of generated images with that of real MRI images \cite{heusel2017gans-a01,bikowski2018demystifying-fc8}. 


To avoid treating multiple slices from the same patient as independent observations, quantitative metrics were first averaged at the patient level for each model. Statistical comparisons were then performed across the five models using these patient-level values. For each metric, we applied a Friedman test to assess whether metric values differed across models, followed by paired Wilcoxon signed-rank tests with Holm correction for model-wise comparisons. Given the small cohort size of five patients, these analyses were treated as exploratory and were used to support descriptive interpretation rather than to make definitive claims of model superiority.

\begin{figure}[!b]
    \centering
    \includegraphics[width=\linewidth]{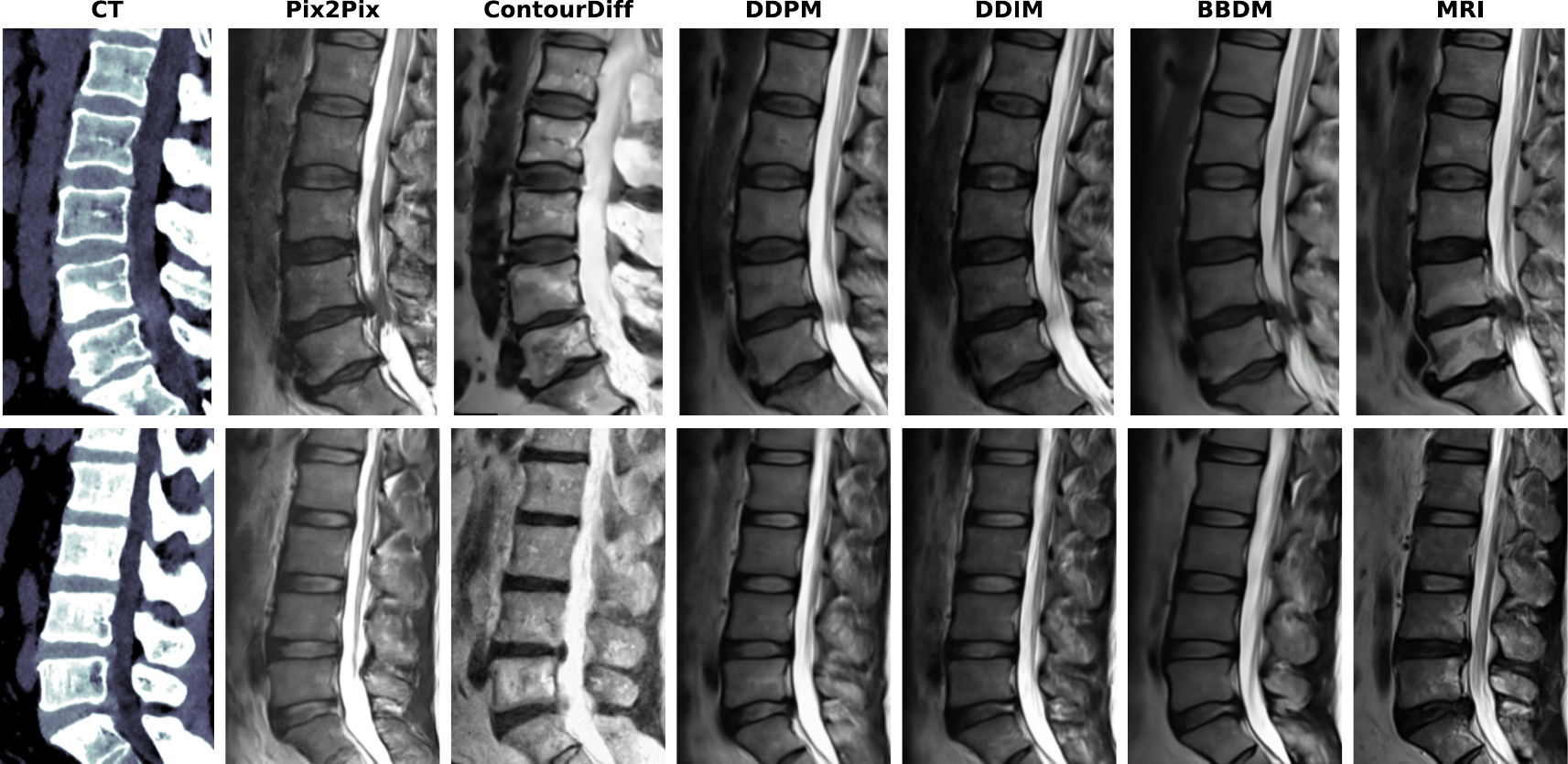}
    \caption{Qualitative comparison of generative models from the held-out test set. From left to right: input CT, synthesised MRIs, and ground truth MRI. Top Row: A patient with confirmed CES. Bottom Row: negative case of CES. The images have been resized to the dimensions of the original CT prior to inferencing.}
    \label{fig:LargeSamplePredictions}
\end{figure}

\subsection{Qualitative Assessment}
\begin{figure}[b!]
    \centering
    \includegraphics[width=\linewidth]{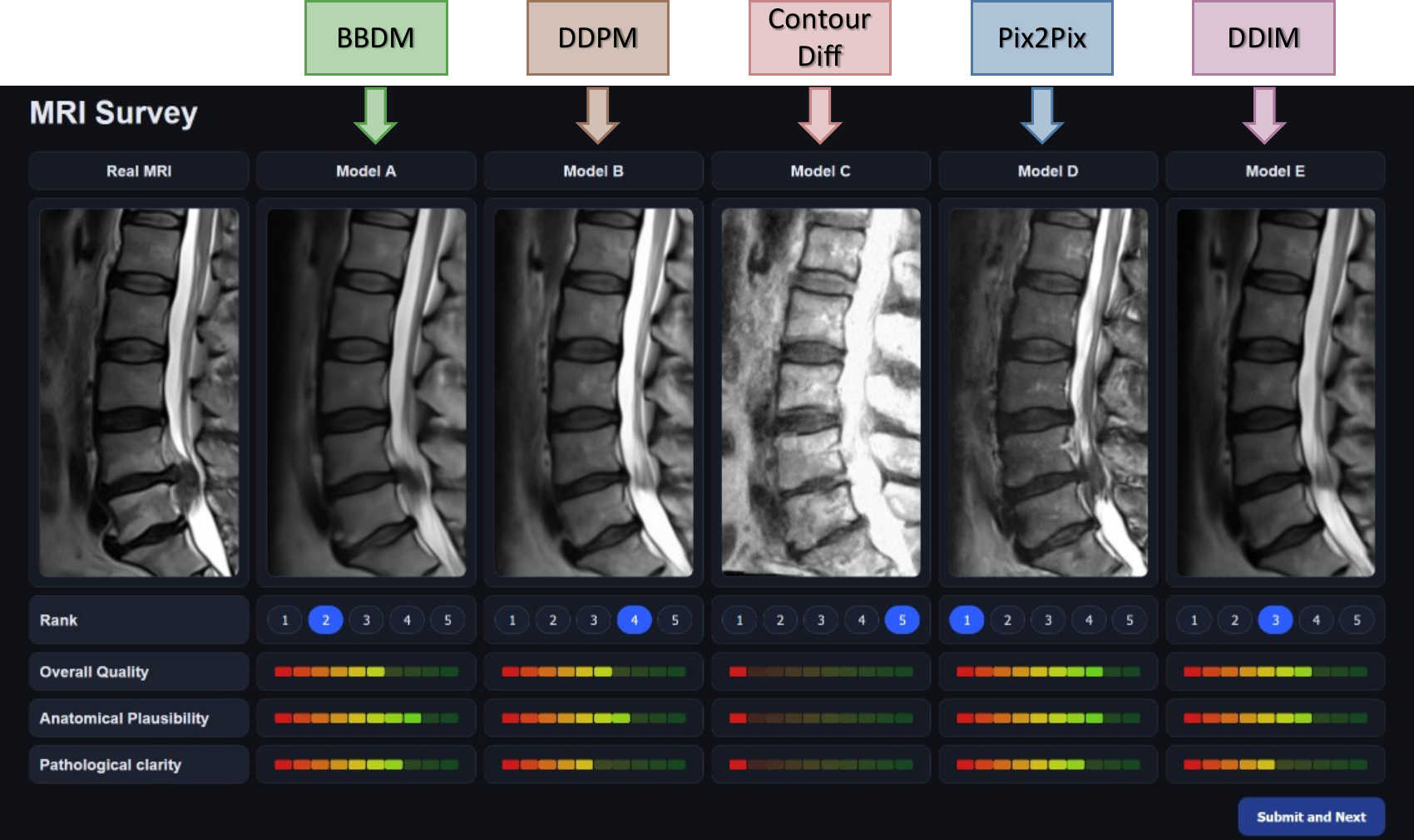}
    \caption{Instance captured from blinded reader-study interface for a suspected Cauda Equina Syndrome case. The expert reader viewed the real MRI reference and anonymised, randomly ordered synthetic MRI outputs labelled as Model A--E, then scored each output for overall quality, anatomical plausibility, and pathological clarity, and assigned a comparative rank. Model identities were added retrospectively for illustration and were not visible during the blinded assessment.}
    \label{fig:assessment_ces}
\end{figure}

\begin{figure}[b!]
    \centering
    \includegraphics[width=\linewidth]{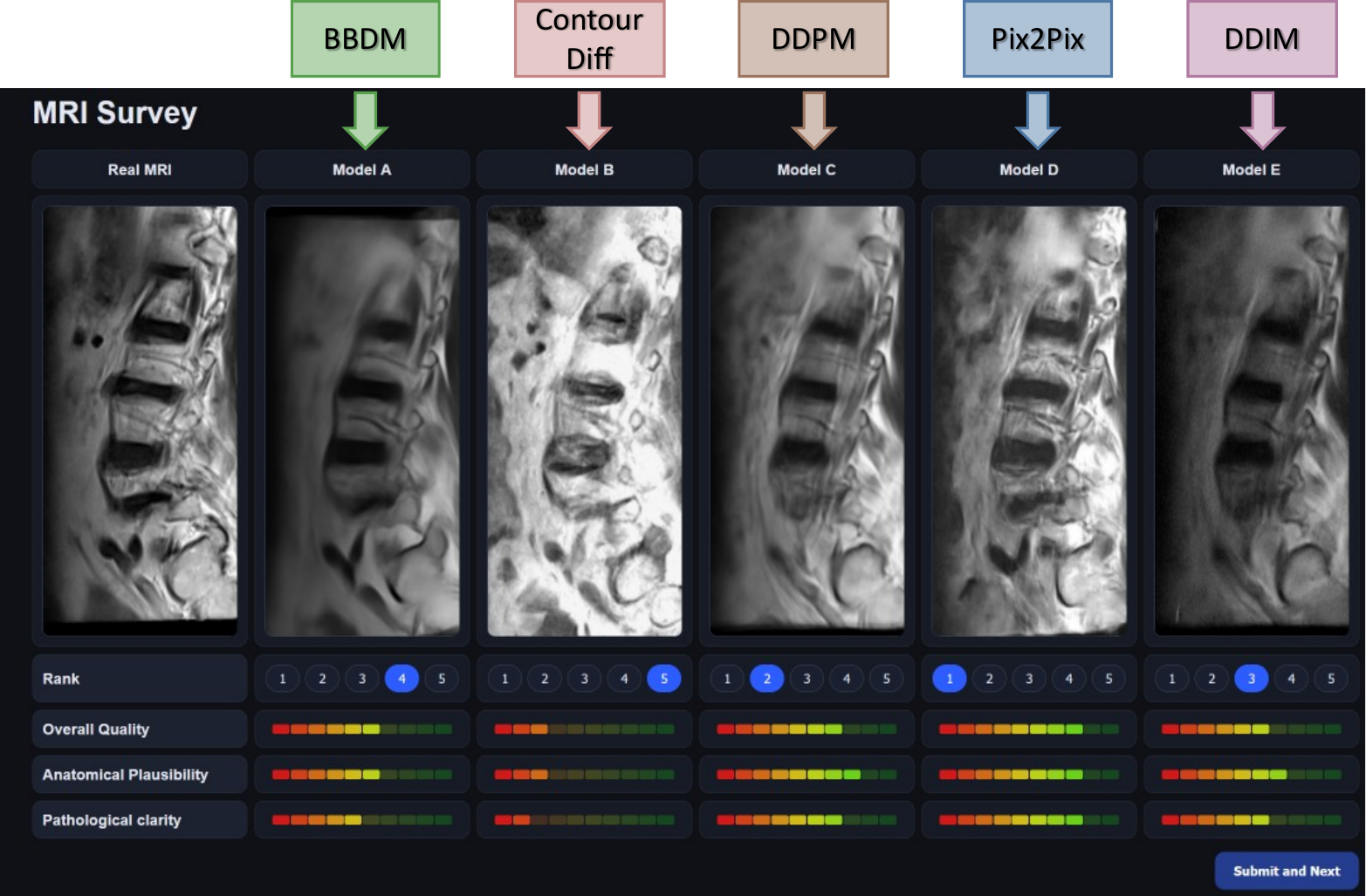}
    \caption{Instance captured from blinded reader-study for a case without imaging features of Cauda Equina Syndrome. Model identities were added retrospectively for illustration and were not visible during the blinded assessment.}
    \label{fig:assessement_other}
\end{figure}

We conducted a blinded, randomised comparative reader study with an expert radiologist. For each evaluated slice, the reference MRI and five synthetic MRI outputs, one from each model, were displayed in randomised order without method labels. The reader first provided a relative ranking of the synthetic outputs according to overall preference, and then scored each output for overall image quality, anatomical plausibility, and pathological clarity using a 10-point ordinal rating scale. These criteria were selected to assess complementary aspects of qualitative performance: the reader's overall visual impression of the generated image, the anatomical correctness of the synthesised spine structures, and the extent to which clinically relevant pathological features were preserved in the synthetic output. Example interfaces from the reader study are shown in \autoref{fig:assessment_ces} and \autoref{fig:assessement_other}.


\section{Results and Discussion}\label{sec:Discussion}

\begin{table}[htbp]
\centering
\caption{Global quantitative metrics across patients, grouped by metric category. Values are reported as mean $\pm$ standard deviation. Most favourable values are shown in bold.}
\label{tab:global_metrics_grouped}
\resizebox{\textwidth}{!}{%
\begin{tabular}{lrrrrr}
\toprule
Metric & BBDM & ContourDiff & DDIM & DDPM & Pix2Pix \\
\midrule

\multicolumn{6}{l}{\textbf{Pixel fidelity}} \\
MSE $\downarrow$ 
& \textbf{93.619 $\pm$ 6.896} 
& 104.369 $\pm$ 4.124 
& 95.219 $\pm$ 7.641 
& 97.194 $\pm$ 6.265 
& 100.775 $\pm$ 3.825 \\

MAE $\downarrow$ 
& 139.230 $\pm$ 24.246 
& 103.260 $\pm$ 20.674 
& 143.030 $\pm$ 30.471 
& 112.047 $\pm$ 27.907 
& \textbf{99.794 $\pm$ 21.291} \\

PSNR $\uparrow$ 
& \textbf{28.429 $\pm$ 0.327} 
& 27.949 $\pm$ 0.180 
& 28.359 $\pm$ 0.372 
& 28.264 $\pm$ 0.291 
& 28.100 $\pm$ 0.164 \\

\multicolumn{6}{l}{\textbf{Structural similarity}} \\
SSIM $\uparrow$ 
& \textbf{0.462 $\pm$ 0.099} 
& 0.291 $\pm$ 0.079 
& 0.437 $\pm$ 0.103 
& 0.460 $\pm$ 0.097 
& 0.405 $\pm$ 0.087 \\

MS-SSIM $\uparrow$ 
& 0.669 $\pm$ 0.125 
& 0.462 $\pm$ 0.126 
& 0.649 $\pm$ 0.161 
& \textbf{0.680 $\pm$ 0.130} 
& 0.654 $\pm$ 0.122 \\

CW-SSIM $\uparrow$ 
& 0.804 $\pm$ 0.262 
& \textbf{0.814 $\pm$ 0.273} 
& \textbf{0.814 $\pm$ 0.273} 
& 0.812 $\pm$ 0.271 
& 0.788 $\pm$ 0.215 \\

UIQI $\uparrow$ 
& 0.188 $\pm$ 0.075 
& 0.082 $\pm$ 0.031 
& 0.173 $\pm$ 0.068 
& \textbf{0.191 $\pm$ 0.075} 
& 0.146 $\pm$ 0.062 \\

\multicolumn{6}{l}{\textbf{Perceptual similarity}} \\
LPIPS $\downarrow$ 
& 0.410 $\pm$ 0.087 
& 0.517 $\pm$ 0.094 
& 0.381 $\pm$ 0.093 
& 0.387 $\pm$ 0.094 
& \textbf{0.380 $\pm$ 0.078} \\

DISTS $\downarrow$ 
& 0.262 $\pm$ 0.038 
& 0.285 $\pm$ 0.046 
& 0.277 $\pm$ 0.047 
& 0.236 $\pm$ 0.044 
& \textbf{0.228 $\pm$ 0.042} \\

\multicolumn{6}{l}{\textbf{Distributional similarity}} \\
WD $\downarrow$ 
& \textbf{14.654 $\pm$ 10.006} 
& 45.410 $\pm$ 27.292 
& 19.167 $\pm$ 13.387 
& 17.226 $\pm$ 12.845 
& 19.083 $\pm$ 10.607 \\

FID $\downarrow$
& \textbf{1.171 $\pm$ 0.162}
& 1.194 $\pm$ 0.140
& 1.176 $\pm$ 0.157
& 1.188 $\pm$ 0.138
& 1.221 $\pm$ 0.267 \\

KID $\downarrow$ 
& 0.121 $\pm$ 0.055
& 0.109 $\pm$ 0.042
& 0.079 $\pm$ 0.036
& \textbf{0.072 $\pm$ 0.049}
& 0.077 $\pm$ 0.021 \\

\bottomrule
\end{tabular}%
}
\end{table}

\autoref{tab:global_metrics_grouped} present the global quantitative performance of the models. BBDM showed the strongest apparent performance across several global metrics, achieving the most favourable values for MSE, PSNR, SSIM, WD, and FID. This suggests that the bridge-diffusion formulation was effective at producing outputs that were globally close to the reference MRI distribution and structurally aligned under conventional image-similarity measures. However, this apparent advantage should be interpreted with caution. Qualitative inspection suggested that BBDM outputs were often smoother, with reduced high-frequency texture variation. Such smoothing can improve several full-reference metrics by reducing pixel-wise error and stabilising global structural similarity, even when clinically relevant fine detail is attenuated. This behaviour is consistent with prior observations that common image-quality metrics may reward smooth or visually regular outputs without necessarily reflecting clinical interpretability \cite{dohmen2024similarity-f53}.

The metric groups also reveal that no single model was uniformly superior. Pix2Pix achieved the best MAE and performed best on the perceptual metrics LPIPS and DISTS, suggesting that despite weaker performance on several pixel- and structure-based measures, its outputs may preserve image characteristics that are more aligned with feature-based perceptual similarity. In contrast, ContourDiff performed poorly across most metrics, particularly SSIM, MS-SSIM, UIQI, LPIPS, DISTS, and Wasserstein Distance, suggesting limited suitability of the unpaired translation approach for this low-data CT-to-MRI setting. Interestingly, BBDM achieved the best FID but the worst KID, highlighting instability in distribution-level evaluation under small-sample conditions. Although FID and KID were estimated across repeated experiments to improve robustness, both metrics are known to be sensitive in low-data regimes and should therefore be treated as descriptive rather than definitive. Overall, these results demonstrate that global quantitative metrics can identify broad model-dependent differences, but they do not fully capture the clinically relevant image qualities assessed in the blinded reader study.

Patient-level statistical testing indicated that quantitative metric values varied across models for most metrics, with significant differences observed for 11 of the 12 evaluated measures. CW-SSIM was the only metric that did not show evidence of model-related variation. However, after Holm correction, pairwise Wilcoxon tests did not identify statistically significant differences between individual model pairs. These findings suggest that the quantitative metrics are sensitive to model choice, but the small number of patients limits statistical certainty. We therefore interpret the metric trends descriptively and in conjunction with the blinded reader assessment, rather than as evidence that any single model is statistically superior.

\begin{figure}[t!]
    \centering
    \includegraphics[width=\linewidth]{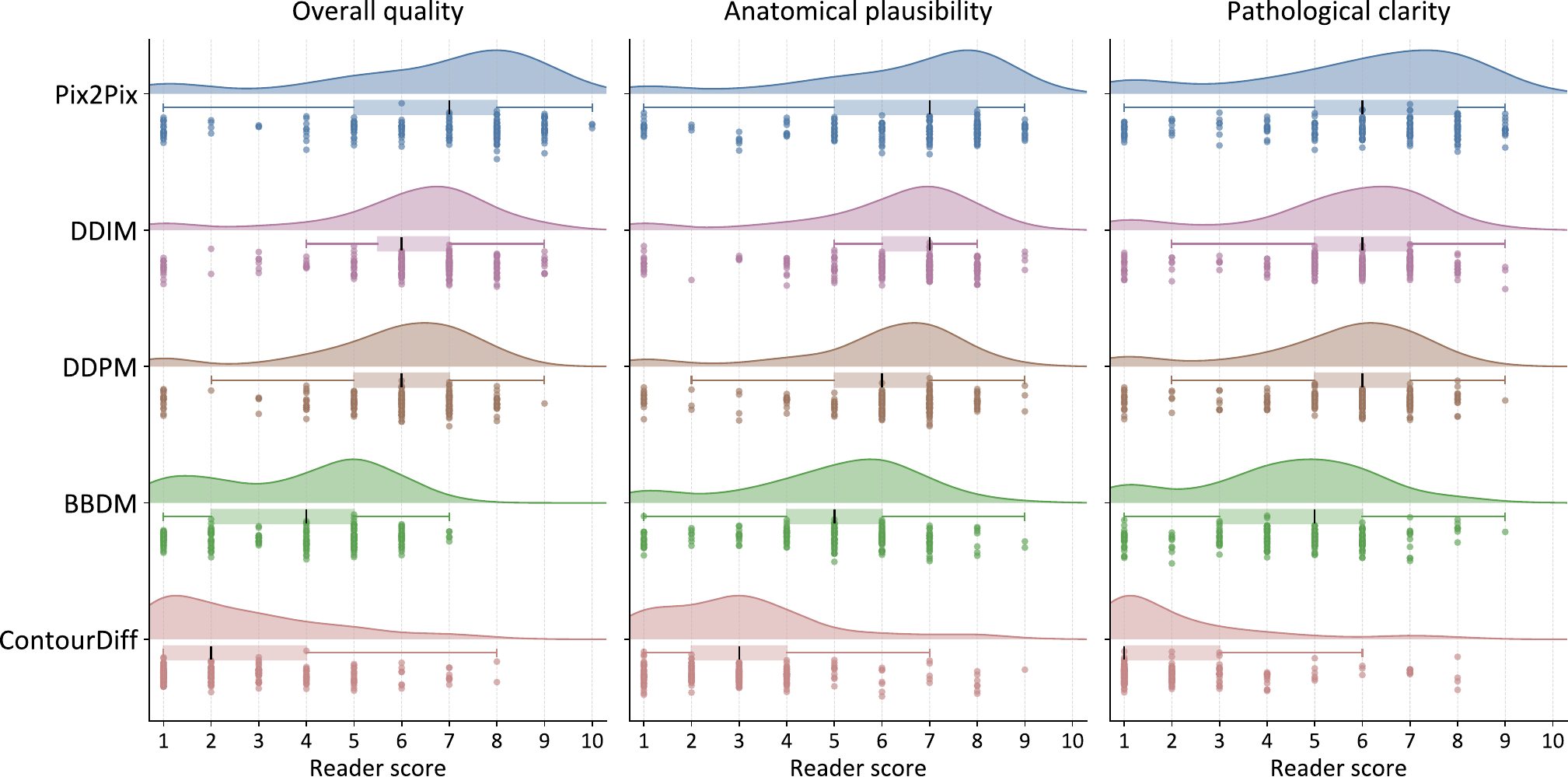}
    \caption{Distribution of blinded reader ratings for each CT-to-MRI synthesis model across overall quality, anatomical plausibility, and pathological clarity. Scores were assigned independently on a 1--10 scale, with higher values indicating more favourable assessment. Raincloud plots show the score density and individual reader scores for each model, with black bars indicating median values. Pix2Pix achieved the highest median score across all three assessment axes, although its ratings showed greater variability. DDIM and DDPM followed closely with comparatively tighter score distributions, while ContourDiff consistently received the lowest ratings across all criteria.}
    \label{fig:raincloud}
\end{figure}
\autoref{fig:assessment_ces} and \autoref{fig:assessement_other} are two specific examples from a post-survey expert feedback. The feedback provided additional context for how the reader assessed the images and assigned the scores. Overall quality was interpreted pragmatically as the clarity of anatomical boundaries, presence of blurring or artefacts, and whether the image resembled a realistic MRI rather than appearing artificially smooth. Anatomical plausibility was judged by how closely the visible anatomy matched the reference MRI, including whether vertebral bodies, disc spaces, and soft-tissue structures could be clearly identified. Pathological clarity was treated as the most clinically consequential criterion: when pathology was visible on the reference MRI (\autoref{fig:assessment_ces}), readers prioritised whether the synthetic image reproduced the abnormality and its relationship to the spinal canal; when pathology was not obvious, they considered whether the image quality and anatomical plausibility would still allow a disease process to be assessed. This feedback supports the interpretation that reader preferences were not based on visual realism alone, but on whether the synthetic images preserved clinically actionable anatomy and pathology.

\begin{figure}[t!]
    \centering
    \includegraphics[width=\linewidth]{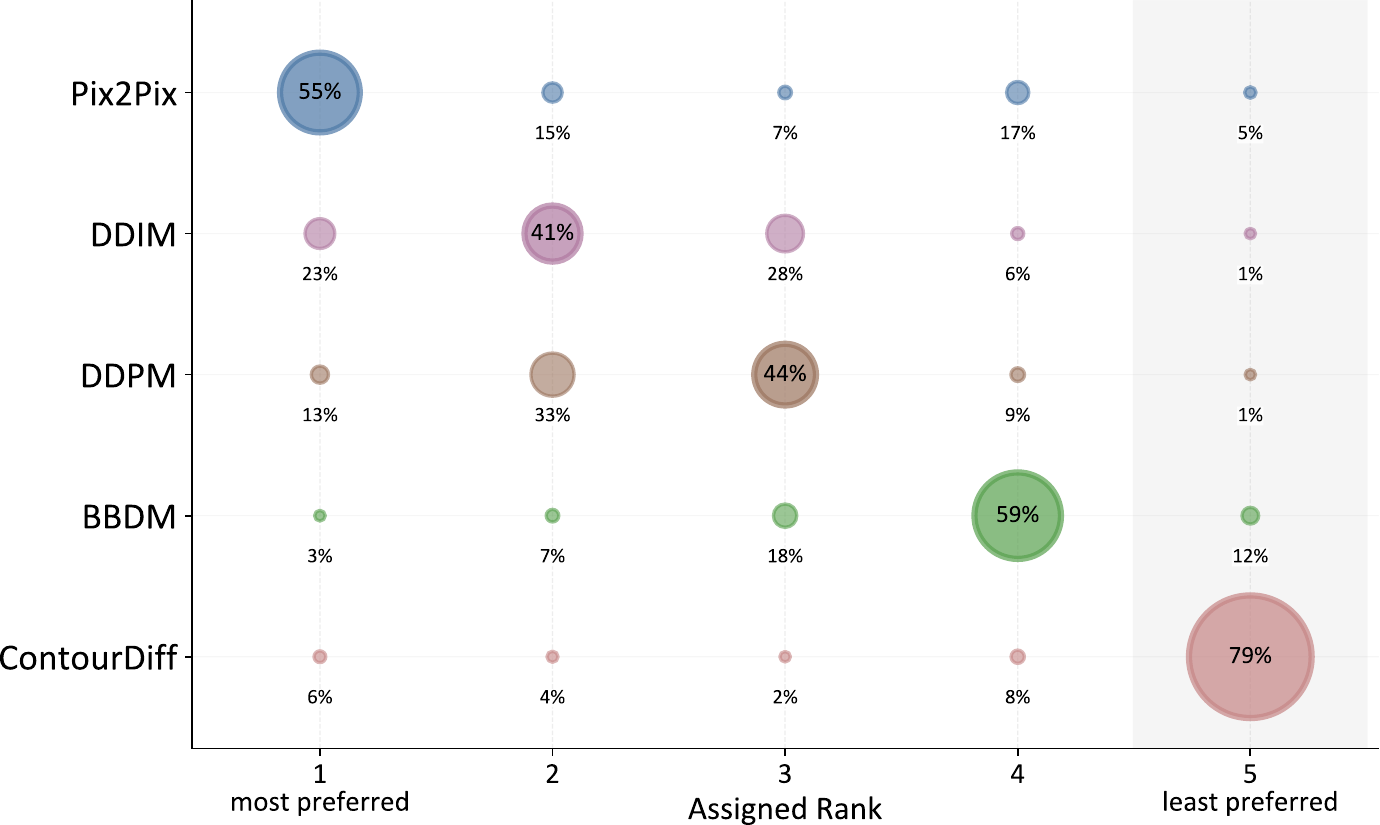}
    \caption{Distribution of blinded comparative rankings assigned to synthetic MRI outputs from each model. Rank 1 indicates the most preferred image and rank 5 indicates the least preferred image; bubble size and percentage labels show the proportion of times each model received each rank. Pix2Pix was most frequently ranked as the preferred output, whereas ContourDiff was predominantly assigned the lowest rank, indicating poor reader preference for the unpaired modality-translation approach in this task.}
    \label{fig:bubble_rankings}
\end{figure}
\autoref{fig:raincloud} and \autoref{fig:bubble_rankings} summarise the blinded clinical assessment of the synthetic MRI outputs. Across overall quality, anatomical plausibility, and pathological clarity, Pix2Pix received the highest median reader scores, although its distributions were relatively broad, indicating variability in observer assessment. DDIM and DDPM showed more central score distributions, while BBDM received intermediate-to-lower scores despite favourable performance in some quantitative metrics. ContourDiff consistently received the lowest ratings across all three clinical criteria. The comparative ranking analysis reinforces this pattern: Pix2Pix was most frequently assigned rank 1, whereas ContourDiff was predominantly assigned rank 5, in contrast to Pix2Pix's sub-par performance in the quantitative assessment. Together, these results show that clinical preference does not map directly onto quantitative performance alone, and that reader evaluation provides complementary evidence about perceived anatomical and pathological usefulness.

\section{Conclusion} \label{sec:Conclusion}

This study demonstrates that CT-to-MRI synthesis for emergency lumbar spine imaging is technically feasible, but that current generative models remain insufficiently characterised for clinical substitution. Across global quantitative metrics, BBDM showed the strongest apparent performance, suggesting that bridge-diffusion models can produce outputs that are structurally and distributionally close to reference MRI. However, this advantage did not translate directly to blinded clinical preference, where Pix2Pix received the most favourable reader scores and rankings across overall quality, anatomical plausibility, and pathological clarity despite being a relatively older generative method. These findings reinforce that conventional image-similarity metrics provide only a partial view of synthetic image quality and may favour visually smooth or globally consistent outputs without fully capturing clinically actionable anatomy and pathology.

The results also show that no model can be considered uniformly superior. Statistical testing suggested model-dependent variation across most metrics, but post-hoc corrected pairwise comparisons did not identify robust individual model differences, reflecting the limitations imposed by the small test cohort. Future work would therefore expand evaluation to larger datasets, newer generation generative models like conditional flow matching models, richer clinician-led assessment, and more domain-aligned quantitative measures, including radiomics-based metric, and patch-wise or anatomy-aware analyses. Overall, progress in generative CT-to-MRI translation should be guided not only by model architecture and global fidelity scores, but by clinician input, deterministic behaviour, and evaluation frameworks that prioritise patient-level and pathology-level reliability.

\begin{credits}
\subsubsection{\ackname} This publication has emanated from research conducted with the financial support of Taighde Éireann – Research Ireland, under Grant number [23/RC/13506] at the Research Ireland Centre - Rinn Artificial Intelligence. Additionally, this project received grants from the Mater Hospital Foundation and the UCD AI Healthcare Hub. 

\subsubsection{\discintname}
The authors have no competing interests to declare that are relevant to the content of this article.
\end{credits}
\bibliographystyle{splncs04}
\bibliography{mybib}
\end{document}